\documentclass[pdflatex,sn-nature]{sn-jnl}
\usepackage{helvet}

\usepackage{graphicx}%
\usepackage{multirow}%
\usepackage{amsmath,amssymb,amsfonts}%
\usepackage{amsthm}%
\usepackage{mathrsfs}%
\usepackage[title]{appendix}%
\usepackage{xcolor}%
\usepackage{textcomp}%
\usepackage{manyfoot}%
\usepackage{booktabs}%
\usepackage{algorithm}%
\usepackage{algorithmicx}%
\usepackage{algpseudocode}%
\usepackage{listings}%

\usepackage{longtable}
\usepackage{array}
\usepackage{siunitx}
\usepackage{listings}

\newcommand{\rev}[1]{#1}

\theoremstyle{thmstyleone}%
\theoremstyle{thmstyletwo}%

\theoremstyle{thmstylethree}%

\begin{document}

\title[Article Title]{Multilingual classification across the Alzheimer’s disease continuum comparing linguistic features with fine-tuned language models}

\author[1,2]{\fnm{Yonghua} \sur{Huang}}

\author[3]{\fnm{Ercong} \sur{Nie}}

\author[4]{\fnm{Hong} \sur{Jiang}}

\author[1,5]{\fnm{Wolfram} \sur{Hinzen}}

\author*[1]{\fnm{Rui} \sur{He}}
\email{rui.he@upf.edu}

\affil[1]{
  \orgdiv{Grammar and Cognition Lab, Department of Translation \& Language Sciences},
  \orgname{Universitat Pompeu Fabra},
  \orgaddress{\city{Barcelona}, \country{Spain}}
}

\affil[2]{
  \orgdiv{Department of Language Science and Technology},
  \orgname{Saarland University},
  \orgaddress{\city{Saarbrücken}, \country{Germany}}
}

\affil[3]{
  \orgdiv{School of Foreign Languages},
  \orgname{Shanghai Jiao Tong University},
  \orgaddress{\city{Shanghai}, \country{China}}
}

\affil[4]{
  \orgname{Zhuhai People's Hospital (The Affiliated Hospital of Beijing Institute of Technology, Zhuhai Clinical Medical College of Jinan University)},
  \orgaddress{\city{Zhuhai}, \country{China}}
}

\affil[5]{
  \orgname{Institució Catalana de Recerca i Estudis Avançats (ICREA)},
  \orgaddress{\city{Barcelona}, \country{Spain}}
}

\abstract{Speech and language provide scalable, non-invasive signals of cognitive change across the Alzheimer’s disease (AD) continuum, but how such information is best represented computationally in multilingual settings remains unclear. We pooled 1,019 picture-description transcripts in English, Chinese, and Greek and compared three approaches for three-group classification of healthy controls (HC), mild cognitive impairment (MCI), and probable AD (pAD): a feature-based machine-learning pipeline combining lexical-morphosyntactic, semantic, and LLM-as-a-judge discourse features; conventional fine-tuning of multilingual pretrained language models; and prompt-based fine-tuning. \rev{The feature-based model using all feature families achieved a macro-F1 of 0.568.} \rev{The highest observed scores for vanilla and prompt-based fine-tuning were 0.700 (XLM-RoBERTa-base) and 0.705 (multilingual BERT), respectively. The 0.005 difference is descriptive.} \rev{The findings characterize prediction within a pooled multilingual benchmark. Exploratory analyses showed that feature associations and held-out-language performance varied across languages and corpora.}}


\maketitle

\section{Introduction}
Alzheimer’s disease (AD) is a progressive neurodegenerative disorder that disrupts cognition and everyday functioning and imposes a substantial and growing societal burden \cite{noauthor_2025_2025}. Although biomarker-based diagnosis has advanced considerably, established procedures such as PET imaging and cerebrospinal fluid testing remain relatively resource-intensive, motivating complementary approaches that are accessible, repeatable, and scalable \cite{jack_revised_2024}. Speech and language are particularly promising in this regard. Connected speech draws on lexical retrieval, grammatical encoding, semantic integration, and discourse organization, making it sensitive to changes in how information is selected, structured, and maintained as cognition declines. Recent studies have identified such alterations across the pathology, including subjective cognitive decline, mild cognitive impairment (MCI), and AD, while advances in natural language processing (NLP) have increasingly enabled their automated quantification \cite{shakeri_natural_2025, nyongesa_ad_2025, lima_evaluating_2025}.

\rev{Language impairment is well-established in AD pathology, with changes reported across lexical-semantic, grammatical, and discourse levels and across different stages of cognitive impairment \cite{slegers_connected_2018, mueller_connected_2018}.} Connected speech is particularly informative because these components of language have to operate jointly as an utterance unfolds: words are selected and related, grammatical configurations are constructed, and information is maintained and organized across a developing discourse. It therefore provides an observable readout of how cognitive content is organized through language, rather than a measure of any single linguistic operation. This has motivated the growing use of spontaneous and semi-structured speech in computational studies of cognitive decline, where NLP can quantify both conventional linguistic markers and more context-sensitive properties of language use \cite{flick_automatically_2025}. Picture description has been widely used to provide a relatively standardized context for eliciting connected speech while preserving substantial individual variation in language production \cite{fromm_case_2024, richard_linguistic_2024}.

Computational approaches have traditionally represented speech through predefined linguistic measures for quantitative analysis and predictive modeling, including lexical, morphosyntactic, semantic, acoustic, and discourse-level measures \cite{ding_speech_2024}. Recent approaches utilize large language models (LLMs) as a judge on the elicited speech and extend the feature engineering framework by allowing higher-level characteristics that are difficult to formalize with conventional measures estimated directly from the transcript \cite{heitz_linguistic_2025}. Yet the basic computational commitment remains similar: language is first reduced to a predefined set of measurements, and classification operates on that representation. What can be recovered diagnostically is therefore partly determined by what has been chosen to measure.

In the present study, we directly compared these alternative ways of representing diagnostic information in language. Using pooled picture-description transcripts in English, Mandarin Chinese, and Greek, we evaluated three strategies for distinguishing HC, MCI, and probable AD (pAD): (i) gradient boosting over lexical-morphosyntactic, semantic, and LLM-as-a-judge-based discourse features; (ii) end-to-end fine-tuning of multilingual LLMs; and (iii) prompt-based fine-tuning of the same models. All models were evaluated under a common participant-disjoint training, validation, and held-out test framework, allowing their performance to be compared under the same data conditions. \rev{In this way, the study asks how diagnostic information in connected speech is best represented computationally in a multilingual setting, and how the effectiveness of these representations varies across diagnostic stages and languages. The primary evaluation concerns prediction within the pooled benchmark. Exploratory held-out-language analyses assess transfer under the available corpus conditions.}

\section{Methods}
\subsection{Dataset construction and transcript preparation}
We assembled a pooled dataset from TAUKADIAL \cite{luz_connected_2024} (English and Chinese), ADReSSo \cite{luz_detecting_2021} (English), ADReSS-M \cite{luz_overview_2023} (English and Greek), the DementiaBank English Kempler Corpus \cite{kempler_syntactic_1987}, the DementiaBank English Lu Corpus \cite{lanzi_dementiabank_2023}, \rev{the separate DementiaBank Mandarin Lu Corpus from Taiwan \cite{lanzi_dementiabank_2023},} and the NCMMSC 2021 Alzheimer's Disease Recognition Competition dataset (Chinese) \cite{ying_multimodal_2023}.\footnote{The NCMMSC dataset was downloaded from \url{https://github.com/lzl32947/NCMMSC2021_AD_Competition/tree/dev} on 10 November 2024.} For ADReSSo, we used the matched transcripts originally available through DementiaBank.\footnote{\url{https://talkbank.org/dementia/}} \rev{The Kempler, English Lu, and Mandarin Lu corpora were used as provided by DementiaBank.\footnote{The English and Mandarin Lu records are distributed separately at \url{https://talkbank.org/dementia/access/English/Lu.html} and \url{https://talkbank.org/dementia/access/Mandarin/Lu.html}.}} For corpora processed from audio recordings, transcripts were generated using automatic speech recognition. ADReSS-M recordings were transcribed using Whisper large-v3 \cite{radford_robust_2022}. For TAUKADIAL, the English recordings were transcribed using Whisper large-v3, whereas the Mandarin recordings were transcribed using Whisper large-v2. Whisper large-v2 was selected for the Mandarin recordings after a manual comparison of outputs generated by large-v2 and large-v3 indicated better overall transcription quality with large-v2. For the NCMMSC dataset, the first author manually identified and segmented the picture-description portions of the original recordings; the extracted segments were subsequently transcribed using Whisper large-v2.

Eligible samples were picture-description transcripts from healthy older adults serving as HC, individuals with MCI, or individuals with pAD. Transcripts in English, Mandarin Chinese, and Greek were included. Samples from other diagnostic groups, such as Parkinson's disease, and samples obtained from non-picture-description tasks, such as verbal-fluency tasks, were excluded before pooling. Each eligible transcript was treated as one recording-level analytical sample. Diagnostic labels were retained from the source corpora and harmonized into the three study categories. After filtering, the analytical dataset comprised 1,019 transcripts: 421 HC, 362 MCI, and 236 pAD. The demographic and clinical characteristics of the three diagnostic groups are presented in Table~\ref{tab:demographics}. Of the 1,019 recordings, 433 were in Mandarin Chinese, 532 in English, and 54 in Greek. \rev{The analytical metadata identify 650 unique participants. Table~\ref{tab:revision_corpus} shows diagnostic coverage by corpus and language. TAUKADIAL used NIA-AA criteria in both cohorts, with neuropsychological assessment and Clinical Dementia Rating (CDR) in the English cohort and neurologist assessment, CDR and structural MRI in the Taiwanese cohort \cite{luz_connected_2024}. English Lu diagnoses came from facility records or family reports, and its two MCI records retained the source label. NCMMSC MCI labels were inherited from the challenge release, with participant-level ascertainment criteria unavailable in the documentation used here. The Mandarin Lu recordings were assigned to the harmonized pAD group in the analytical metadata.} 

\begin{table}[htbp]
\caption{Demographic characteristics of the pooled multilingual dataset.}\label{tab:demographics}
\centering
\begin{tabular*}{\linewidth}{@{}lccc@{}}
\toprule
Characteristic & HC & MCI & pAD \\
\midrule
Transcripts, $n$ & 421 & 362 & 236 \\
Age missing, $n$ & 30 & 75 & 69 \\
Age, years, mean (SD) & 69.69 (7.60) & 74.39 (7.13) & 71.19 (7.65) \\
Female, \% & 63.66 & 56.08 & 58.05 \\
MMSE missing, $n$ & 57 & 77 & 85 \\
MMSE, mean (SD) & 29.02 (1.11) & 25.84 (3.63) & 18.33 (5.42) \\
\botrule
\end{tabular*}
\begin{flushleft}
\footnotetext{Note: HC, healthy controls; MCI, mild cognitive impairment; pAD, probable Alzheimer's disease; MMSE, Mini-Mental State Examination; SD, standard deviation.} 
\end{flushleft}
\end{table}

The number of recordings exceeded the number of unique participants because several source corpora included more than one eligible picture-description prompt, speech-elicitation task, or recording session per participant. Each eligible task-specific recording was retained as a separate analytical sample. The use of multiple task- or segment-level speech samples from the same participant is well established in clinical speech machine-learning research \cite{balabin_natural_2025, melshin_taking_2025, he_predicting_2026}. 

The pooled benchmark was necessarily heterogeneous because the source corpora differed in language, picture-description stimuli and elicitation protocols, recording conditions, transcription methods, diagnostic procedures, and the number of eligible recordings contributed by each participant. This heterogeneity was intrinsic to the available multilingual clinical-speech resources and could not be fully eliminated without substantially reducing the sample size and narrowing the linguistic and clinical coverage of the benchmark. We therefore retained this variability while applying common eligibility criteria, harmonizing the diagnostic labels, and enforcing participant-disjoint data splits.

Data hosted by DementiaBank were accessed and used only after the required authorization had been obtained. The remaining datasets were downloaded from publicly accessible online sources, with the corresponding links provided in the relevant citations or footnotes. All datasets were used in accordance with their applicable access and data-use conditions. This study constituted a secondary analysis of existing data and involved neither the recruitment of new participants nor the collection of new participant data. Ethical approval and informed-consent procedures for the original data collection are reported in the corresponding source publications.

\subsection{Dataset split}
The pooled dataset was divided into training, validation, and test sets in an 80:10:10 ratio. To prevent participant-level information leakage and overly optimistic performance estimates, data splitting was performed at the participant level and stratified by diagnosis and language so that all samples from a participant remained in a single partition.  The distributions of recordings and unique participants across the training, validation, and test sets are presented in Table~\ref{tab:data_distribution}. \rev{The revised gradient-boosting analysis selected hyperparameters exclusively within the training partition. The language models used the training partition for parameter estimation and the validation partition for model selection and early stopping.} A random seed of 42 was used for dataset split and model training.

\begin{table}[htbp]
\caption{Distribution of recordings and participants across the training, validation, and test sets.}\label{tab:data_distribution}
\centering
\setlength{\tabcolsep}{4pt}
\begin{tabular}{@{}lccccccccc@{}}
\toprule
Language & \multicolumn{3}{c}{Train} & \multicolumn{3}{c}{Validation} & \multicolumn{3}{c}{Test} \\
\cmidrule(lr){2-4} \cmidrule(lr){5-7} \cmidrule(lr){8-10}
& HC & MCI & pAD & HC & MCI & pAD & HC & MCI & pAD \\
\midrule
Chinese & 119 (53) & 172 (75) & 56 (55) & 25 (11) & 16 (7) & 5 (5) & 14 (8) & 19 (8) & 7 (7) \\
Greek & 22 (22) & 0 (0) & 21 (21) & 5 (5) & 0 (0) & 1 (1) & 1 (1) & 0 (0) & 4 (4) \\
English & 189 (137) & 110 (38) & 115 (115) & 23 (15) & 24 (8) & 14 (14) & 23 (17) & 21 (7) & 13 (13) \\
\midrule
\textbf{Total} & 330 (212) & 282 (113) & 192 (191) & 53 (31) & 40 (15) & 20 (20) & 38 (26) & 40 (15) & 24 (24) \\
\botrule
\end{tabular}
\begin{flushleft}
\footnotetext{Note: Values indicate recordings, with unique participants per cell shown in parentheses. HC, healthy controls; MCI, mild cognitive impairment; pAD, probable Alzheimer's disease.}
\end{flushleft}
\end{table}

\subsection{Feature-based gradient-boosting baseline}
We first constructed a feature-based pipeline in which a gradient-boosting classifier was trained on computational linguistic measures previously associated with AD-related language change. A set of morphosyntactic and semantic features was selected based on previous studies. Morphosyntactic features quantified speech quantity, dependency complexity, distributions of part-of-speech categories and dependency relations, and morphological marking such as tense, mood, person, gender, and number. These features were extracted primarily using the multilingual Stanza pipeline \cite{qi_stanza_2020} and have been widely used to characterize language alterations associated with cognitive impairment and Alzheimer's disease \cite{ivanova_defying_2023, he_episodic_2024, yih_identifying_2025, yih_identifying_2026}.

Semantic features included a group of semantic space features. Every transcript was tokenized by a corresponding Stanza model \cite{qi_stanza_2020}, and words were represented using \rev{separate 300-dimensional fastText models for English, Mandarin Chinese, and Greek (\texttt{cc.en.300}, \texttt{cc.zh.300}, and \texttt{cc.el.300}) \cite{grave_learning_2018}.} We quantified intrinsic dimensionality as an index of semantic-space compressibility \cite{palominos_lexical_2025}, local cosine similarity at lags of 1, 2, and 5 words, global pairwise similarity, and similarity to static and cumulative semantic centroids, retaining both mean and variance where applicable \cite{bedi_automated_2015, jiang_structure_2025, xu_centroid_2020}. We additionally included mean Zipf word frequency from the \texttt{wordfreq} package \cite{speer_rspeerwordfreq_2022} and discourse-level perplexity from language-specific 7B Mistral models: Mistral-7B-Instruct-v0.1 for English \cite{jiang_mistral_2023}, Chinese-Mistral-7B-v0.1 for Chinese \cite{chen2024preparedllm}, and Meltemi-7B-v1 for Greek \cite{voukoutis_meltemi_2024}. Lower-frequency words generally impose greater lexical-processing demands, whereas perplexity served as an index of discourse predictability \cite{colla_semantic_2022,jiang_structure_2025}. \rev{Perplexity was computed as $\exp(\ell)$, where $\ell$ is mean next-token negative log-likelihood in natural-log units. We recovered this quantity from the archived score $2^\ell$ before refitting the feature-based models. Absolute perplexity values depend on the language model and tokenization.} A complete list and definition of the computational linguistic features is provided in Appendix~\ref{secA1}. 

In addition to these conventional measures, we used Qwen3-32B, a multilingual generative language model (Qwen/Qwen3-32B), to evaluate higher-level discourse properties \cite{yang_qwen3_2025}. Many conventional linguistic features provide only indirect proxies for discourse organization and require researcher interpretation to relate them to clinically relevant phenomena, which may sometimes lead to inaccurate or incomplete interpretations of discourse organization \cite{he_reduced_2026}. We therefore additionally adopted an \textit{LLM-as-a-judge} approach, leveraging the model's contextual language understanding to make holistic transcript-level judgments of higher-level discourse characteristics  \cite{heitz_linguistic_2025}. The model specifically evaluated each transcript on six dimensions: coherence, content richness, tangentiality, empty speech, compensatory strategies, and reduced speech episodicity. Specific definitions, rating scales, and prompts are provided in Appendix~\ref{secA2}. \rev{Perplexity measures how predictable the observed token sequence is under a causal language model. The six Qwen scores instead represent rubric-based judgments about discourse organization and content.}

\rev{Missing feature values occurred in three transcripts (two training, one test). Semantic summaries could be undefined for very short transcripts or when too few eligible content-word pairs were available. Dependency optimality was undefined when its reference distances coincided. The revised pipeline applied constant-zero imputation, z-score standardization, ANOVA-based FDR feature selection ($\alpha=0.05$), and gradient boosting in that order. We used five-fold stratified group cross-validation within the training set, grouping by participant. The entire pipeline was fit within each training fold before scoring the corresponding validation fold. The grid comprised 5, 10, 15, 50, and 100 estimators, learning rates of 0.01, 0.1, and 0.5, and depths of 3, 5, and 10. The configuration maximizing mean validation-fold macro-F1 was refit on the full training partition and applied to the held-out test set. Gradient boosting was fixed as the classifier family for this reanalysis. Seven feature sets were evaluated, including all conventional features together (syntax plus semantics) with and without the six Qwen ratings.}

\subsection{Fine-tuning pipelines}
Beyond feature engineering, LLMs can be fine-tuned directly on speech transcripts for AD classification, allowing task-relevant contextual representations to be learned from the data rather than relying solely on predefined linguistic features \cite{farzana_domain_2024}. We evaluated two complementary strategies for adapting multilingual language models to the three-class classification of HC, MCI, and pAD: vanilla fine-tuning and prompt-based fine-tuning. Three multilingual models were compared: multilingual BERT (google-bert/bert-base-multilingual-uncased \cite{devlin_bert_2019}), XLM-RoBERTa-base (FacebookAI/xlm-roberta-base, \cite{conneau_unsupervised_2020}), and XLM-RoBERTa-large (FacebookAI/xlm-roberta-large, \cite{conneau_unsupervised_2020}). \rev{We selected multilingual BERT and XLM-R based on prior work using BERT for AD detection from speech transcripts and XLM-R for multilingual classification \cite{farzana_domain_2024}. Given the limited number of labeled participants, we were concerned about overfitting when fine-tuning substantially larger generative models.}

\textbf{Vanilla fine-tuning}
Vanilla fine-tuning refers to the conventional adaptation of a language model to a downstream classification task by adding a task-specific classification head and jointly updating the pretrained model and classification parameters \cite{devlin_bert_2019}. In the vanilla fine-tuning pipeline, each transcript was tokenized using the corresponding tokenizer and truncated or padded to a maximum length of 512 tokens. The sequence-level representation produced by the pretrained model was passed to a classification head predicting HC, MCI, or pAD. All model parameters were fine-tuned end-to-end. Models were trained using class-weighted cross-entropy loss. To mitigate the effects of class imbalance, we applied inverse-frequency
(balanced) class weights $w_c = N / (K \cdot N_c)$ as the \texttt{weight}
argument of the cross-entropy loss. Given the training split of
804 samples (330 HC, 282 MCI, 192 pAD), this yields weights of
0.812, 0.950, and 1.396 for HC, MCI, and pAD, respectively. Optimization used AdamW with a learning rate tuned per configuration in the
range 2e-5 to 5e-5, a weight decay of 0.01, and
linear warmup over the first 10\% of training steps followed by cosine
decay. A train batch size of 8 was used for the base models and 2 for
XLM-R large, combined with gradient accumulation to yield an effective batch
size of 32--128. Training was conducted for a maximum of 15 epochs, with early stopping after five consecutive epochs without improvement in validation macro-F1. The checkpoint with the highest validation macro-F1 was retained for evaluation, and the random seed was fixed at 42.

\textbf{Prompt-based fine-tuning}
Prompt-based fine-tuning reformulates a downstream classification task as a masked word prediction problem rather than introducing a separate classification head \cite{schick_exploiting_2021}. For masked language models, the input text is combined with a natural-language template containing a \texttt{[MASK]} token, and diagnostic classes are represented by predefined verbalizer words. The probability assigned to each verbalizer at the masked position is then used to determine the predicted class. In our implementation, each transcript was combined with a diagnostic prompt. For example, the template \textit{"The severity of cognitive decline inferred from the passage is \texttt{[MASK]}."} used the verbalizer mapping \textit{\{HC: low, MCI: some, pAD: high\}}. Similarly, the pretrained model was fine-tuned end-to-end on tokenized and truncated/padded transcripts using class-weighted cross-entropy loss and the same parameters as vanilla fine-tuning. The pretrained model was fine-tuned end-to-end to predict the corresponding verbalizer token. As prompt-based performance can be sensitive to both template wording and verbalizer choice \cite{gao_making_2021, liu_pre-train_2023}, we evaluated four prompt-verbalizer configurations. The complete prompts and mappings are shown in Table~\ref{tab:prompts}. All four configurations were evaluated on both the validation and test sets.

\begin{table}[htbp]
\caption{Prompts and verbalizers used for prompt-based fine-tuning.}
\label{tab:prompts}
\centering
\begin{tabular}{@{}p{0.07\textwidth}p{0.58\textwidth}p{0.28\textwidth}@{}}
\toprule
\textbf{Index} & \textbf{Prompt} & \textbf{Verbalizer} \\
\midrule
1 &
The severity of cognitive decline inferred from the passage is \texttt{[MASK]}. &
\{HC: low, MCI: some, pAD: high\} \\

2 &
The degree of cognitive impairment indicated by the passage is \texttt{[MASK]}. &
\{HC: low, MCI: some, pAD: high\} \\

3 &
There are \texttt{[MASK]} signs of dementia, as inferred from this text. &
\{HC: no, MCI: some, pAD: clear\} \\

4 &
Based on this text, \texttt{[MASK]} signs of cognitive decline can be inferred. &
\{HC: no, MCI: some, pAD: clear\} \\
\bottomrule
\end{tabular}
\end{table}

\subsection{\rev{Model evaluation}}
\rev{Macro-F1 was the primary outcome, with accuracy, macro-precision, macro-recall, and class-specific F1 also reported. For the pooled feature models, we used 10,000 paired participant-cluster bootstrap draws of the held-out test set, sampled within language-by-diagnosis strata. Each draw retained all recordings from a sampled participant. We report percentile intervals conditional on the fitted models and the observed split and stratum sizes. In the feature-model transfer analysis, Greek macro-F1 averages over HC and pAD, the two observed Greek test classes.}

\section{Results}

\subsection{Performance of the feature-based pipelines}
\rev{Table~\ref{tab:model_performance} reports the revised feature-based results alongside the fine-tuned models. The full feature model achieved macro-F1 0.568. Qwen ratings alone achieved 0.364; syntax plus semantics achieved 0.546. The paired difference from adding Qwen ratings to syntax and semantics was +0.022 (95\% participant-bootstrap CI -0.067 to +0.111).}

\begin{table}[htbp]
\caption{Comparative performance of all models and feature sets on the multilingual test set.}
\label{tab:model_performance}
\centering

\begin{tabular*}{\linewidth}{@{}lccccccc@{}}
\toprule
\textbf{Feature/Model} & \textbf{Accuracy} & \textbf{Precision} & \textbf{Recall} &
\textbf{F1} & \textbf{F1\_HC} & \textbf{F1\_MCI} & \textbf{F1\_pAD} \\
\midrule

\multicolumn{8}{l}{\textit{Feature-based}} \\
\rev{Syntax} & \rev{0.480} & \rev{0.470} & \rev{0.470} & \rev{0.461} & \rev{0.578} & \rev{0.406} & \rev{0.400} \\
\rev{Semantic} & \rev{0.549} & \rev{0.533} & \rev{0.517} & \rev{0.515} & \rev{0.605} & \rev{0.582} & \rev{0.359} \\
\rev{LLM} & \rev{0.382} & \rev{0.367} & \rev{0.367} & \rev{0.364} & \rev{0.447} & \rev{0.384} & \rev{0.261} \\
\rev{SynSem} & \rev{0.549} & \rev{0.555} & \rev{0.544} & \rev{0.546} & \rev{0.571} & \rev{0.533} & \rev{0.533} \\
\rev{SemLLM} & \rev{0.529} & \rev{0.523} & \rev{0.500} & \rev{0.500} & \rev{0.588} & \rev{0.543} & \rev{0.368} \\
\rev{SynLLM} & \rev{0.490} & \rev{0.481} & \rev{0.479} & \rev{0.469} & \rev{0.593} & \rev{0.406} & \rev{0.409} \\
\rev{Full} & \rev{0.588} & \rev{0.580} & \rev{0.567} & \rev{0.568} & \rev{0.628} & \rev{0.622} & \rev{0.455} \\

\midrule
\multicolumn{8}{l}{\textit{Vanilla fine-tuning}} \\
Multilingual BERT
& 0.657 & 0.665 & 0.669 & 0.665 & 0.625 & 0.649 & 0.720 \\
XLM-R base
& \textbf{0.686} & 0.720 & \textbf{0.690} & \textbf{0.700}
& 0.643 & \textbf{0.684} & \textbf{0.773} \\
XLM-R large
& 0.667 & \textbf{0.725} & 0.680 & 0.675
& \textbf{0.645} & 0.645 & 0.735 \\

\midrule
\multicolumn{8}{l}{\textit{Prompt-based learning}} \\
Multilingual BERT
& \textbf{0.696} & \textbf{0.718} & \textbf{0.698} & \textbf{0.705}
& 0.675 & \textbf{0.684} & \textbf{0.756} \\
XLM-R base
& 0.677 & 0.715 & 0.690 & 0.690
& \textbf{0.699} & 0.657 & 0.715 \\
XLM-R large
& 0.647 & 0.687 & 0.673 & 0.657
& 0.684 & 0.607 & 0.680 \\

\bottomrule
\end{tabular*}%

\begin{flushleft}
\footnotesize
\textit{Note:} SemLLM, semantic and LLM-derived features; SynLLM, syntactic and LLM-derived features; Full, syntactic, semantic, and LLM-derived features; XLM-R, XLM-RoBERTa. \rev{SynSem, syntactic and semantic features. Bold values mark selected maxima in the fine-tuning blocks. The feature-based rows report the revised grouped-cross-validation pipeline.}
\end{flushleft}
\end{table}

\subsection{Performance of the fine-tuning pipelines}
\rev{The highest observed fine-tuned model scores exceeded those of the feature-based pipeline on this split.} Among the vanilla fine-tuning models, XLM-RoBERTa-base achieved the highest macro-F1 (0.700), followed by XLM-RoBERTa-large (0.675) and multilingual BERT (0.665). The highest overall performance was obtained with prompt-based multilingual BERT, which achieved an accuracy of 0.696 and a macro-F1 of 0.705. \rev{The 0.005 gap is a descriptive difference on one split. The compared configurations also used different backbones, and the scores do not establish a reliable benefit from prompting.} Performance also differed across diagnostic classes. For the best-performing prompt-based multilingual BERT model, class-specific F1 scores were 0.675 for HC, 0.684 for MCI, and 0.756 for pAD, indicating the strongest classification performance for the clinical stage of pAD. 

\subsection{Performance across languages}
\rev{To characterize variation in classification performance across languages, we further evaluated the best-performing vanilla and prompt-based models separately across English, Chinese, and Greek test samples (Table~\ref{tab:language_performance}).} The vanilla XLM-RoBERTa-base model performed best in English (F1 = 0.788) but showed lower performance in Chinese (F1 = 0.581). In contrast, prompt-based multilingual BERT showed more comparable performance between English (F1 = 0.717) and Chinese (F1 = 0.617). The Greek estimates were substantially less reliable because the held-out Greek test set contained only five samples. \rev{The apparent F1 of 1.000 for the prompt-based model should therefore be interpreted descriptively.} \rev{These language-specific scores describe subsets of the pooled test set. Training for both fine-tuned models included data from those languages.}

\begin{table}[htbp]
\caption{Performance comparison across languages.}
\label{tab:language_performance}
\centering
\begin{tabular}{@{}llcccc@{}}
\toprule
\textbf{Method} & \textbf{Language} & \textbf{Precision} & \textbf{Recall} & \textbf{F1} & \textbf{Accuracy} \\
\midrule

\multirow{3}{*}{Vanilla fine-tuning}
& Chinese & 0.595 & 0.574 & 0.581 & 0.575 \\
& Greek   & 0.375 & 0.375 & 0.375 & 0.600 \\
& English & \textbf{0.823} & \textbf{0.770} & \textbf{0.788} & \textbf{0.772} \\

\midrule

\multirow{3}{*}{Prompt-based learning}
& Chinese & 0.643 & 0.615 & 0.617 & 0.650 \\
& Greek   & \textbf{1.000} & \textbf{1.000} & \textbf{1.000} & \textbf{1.000} \\
& English & 0.724 & 0.711 & 0.717 & 0.702 \\

\bottomrule
\end{tabular}

\begin{flushleft}
\footnotesize
\textit{Note:} Bold values indicate the highest performance within each modeling approach. The Greek test subset contained only five samples and should therefore be interpreted with caution.
\end{flushleft}
\end{table}

\subsection{\rev{Exploratory language transfer and cohort characterization}}
\rev{We refit the full feature-based pipeline after removing one language from supervised training and internal cross-validation, then evaluated it on that language\textquotesingle s original test subset. Feature extraction continued to use pretrained tools appropriate to each language. For English, macro-F1 was 0.184 with the language held out and 0.553 with pooled training. The corresponding Mandarin Chinese scores were 0.422 and 0.520. The Greek comparison used only five recordings and two observed classes (Appendix~\ref{secA3}).}

\rev{The exploratory feature comparisons used within-language participant medians. Intrinsic dimensionality was lower in MCI than HC in both English and Mandarin Chinese. The direction of the MCI difference in mean sentence length and mean dependency distance reversed between English and Mandarin Chinese. The Greek pAD comparisons were imprecise (Appendix~\ref{secA3}).}

\rev{MMSE was available for Greek HC and pAD and for English HC, MCI, and pAD, but for only HC and MCI in Mandarin Chinese. Within TAUKADIAL, the HC-to-MCI mean MMSE difference was -1.57 points in English and -5.23 points in Mandarin Chinese. A participant-level linear model with HC3 robust standard errors estimated the Chinese-minus-English interaction at -3.65 points (95\% CI: -5.06 to -2.25, p$<$0.001). Repeated scores within participants were collapsed to one score. The cohort composition and missing cells limited broader comparisons (Appendix~\ref{secA3}).}

\subsection{Confusion matrix of the best model}
\begin{figure}
    \centering
    \includegraphics[width=0.8\linewidth]{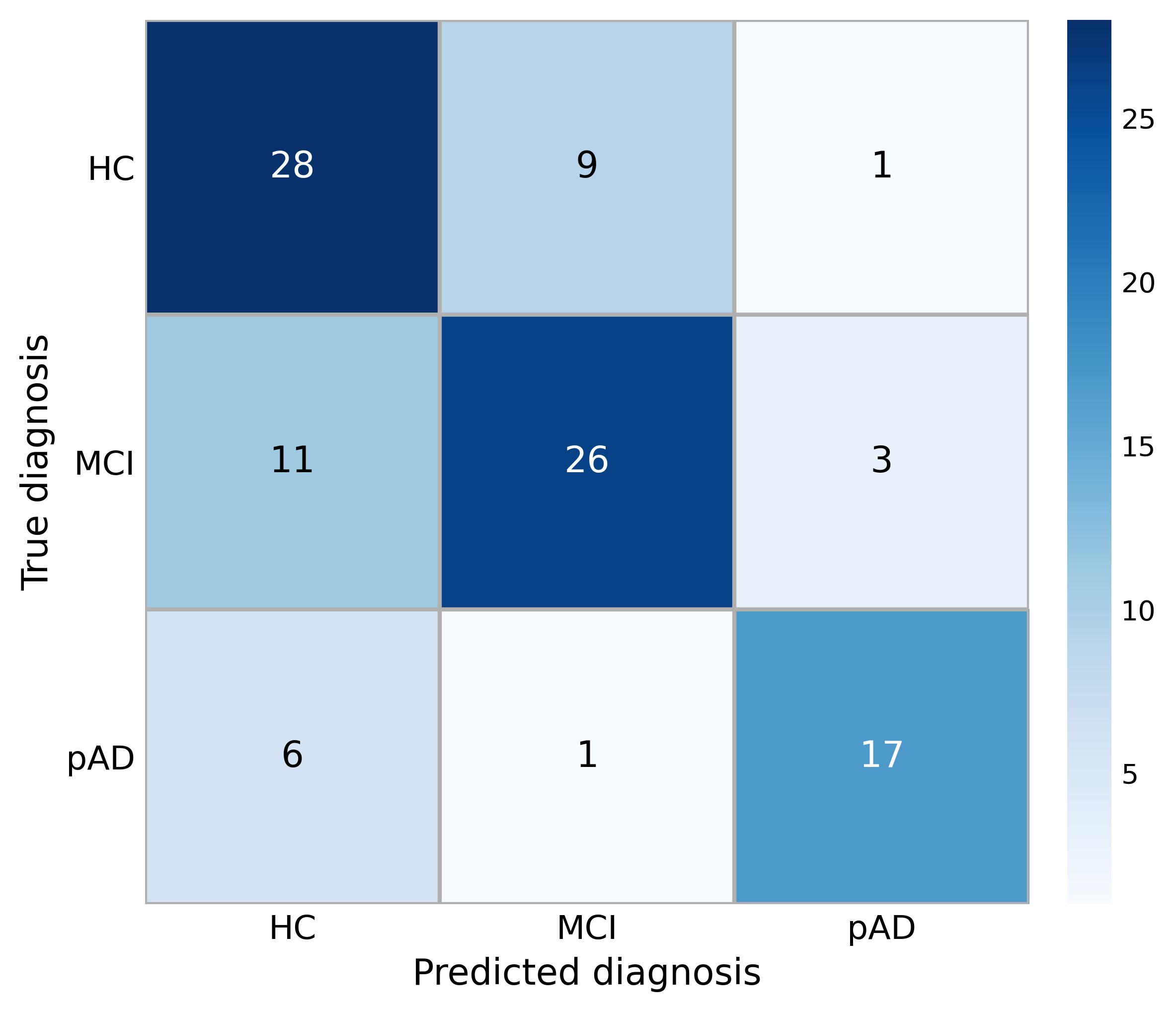}
    \caption{Confusion matrix of the prompt-based multilingual BERT model on the test set.}
    \label{fig:confusion}
\end{figure}

Prompt-based fine-tuned multilingual BERT was the best-performing individual configuration and was therefore selected for confusion matrix inspection. As shown in Figure~\ref{fig:confusion}, the most frequent errors occurred between HC and MCI: 11 MCI samples were classified as HC, and 9 HC samples as MCI. In contrast, confusion between HC and pAD was relatively uncommon, and pAD achieved the highest class-specific F1 score (0.756). Thus, the principal classification difficulty lay in distinguishing MCI from the adjacent stages of the disease continuum.

\section{Discussion}
This study compared feature-based modelling, conventional fine-tuning, and prompt-based fine-tuning for multilingual classification of HC, MCI, and pAD from picture-description transcripts. Across 1,019 picture-description transcripts in three languages, fine-tuned language models generally achieved stronger performance than the feature-based models. The best results were obtained by vanilla fine-tuned XLM-RoBERTa-base (macro-F1 = 0.700) and prompt-based fine-tuned multilingual BERT (macro-F1 = 0.705). This advantage was not simply a function of model size or adaptation strategy: XLM-RoBERTa-large did not outperform its smaller counterpart, and prompting improved performance only for some architectures. The main difficulty was instead concentrated where the clinical distinction itself was least discrete, namely MCI, and performance remained uneven across languages.

The present results compare favourably with previous three-class studies, particularly given that a single multilingual model was applied across English, Mandarin Chinese, and Greek data. Although differences in datasets and evaluation procedures preclude strict numerical comparison, Vincze et al. reported accuracies of 68-70\% for HC-MCI-mAD classification using predefined linguistic features \cite{vincze_linguistic_2022}, while the PROCESS benchmark reported a macro-F1 of 0.550 for HC-MCI-dementia classification \cite{tao2024earlydementiadetectionusing}. More recent work using pretrained models confirms that the three-class classification task remains challenging. Fine-tuning BERT, RoBERTa, and ERNIE on the PROCESS data yielded a test macro-F1 of 0.586 with a cascaded classification strategy, while direct three-class fine-tuning performed substantially lower \cite{liu_leverage_2025}. A larger foundation-model benchmark for HC-MCI-AD classification similarly reported an accuracy of 0.662 for its best text-based model, BERT with pause information, compared with 0.731 for the best speech foundation model \cite{li_early_2026}. MultiConAD provides the closest multilingual reference, reporting three-class accuracies between .59 and .74 across languages and only small and inconsistent benefits from multilingual pooling using fixed text representations and conventional classifiers \cite{shakeri2025multiconadunifiedmultilingualconversational}. In this context, the macro-F1 of 0.700 and 0.705 obtained here suggests that directly adapting multilingual contextual representations can support three-way discrimination even when linguistic heterogeneity is introduced into an already difficult classification challenge. \rev{Across model families, the two highest macro-F1 scores on the held-out split were 0.705 for prompt-based multilingual BERT and 0.700 for vanilla XLM-R. The two configurations performed similarly on this split.}

\rev{The six Qwen ratings showed modest classification performance on their own and added little to the combined syntactic and semantic features. Short picture descriptions may offer few opportunities to observe behaviors such as tangentiality and compensatory strategies. Some ratings may also capture information already represented by conventional linguistic features. Independent human ratings could help clarify which discourse properties the model captures.}

\rev{Within TAUKADIAL, the difference in MMSE scores between HC and MCI was larger in the Mandarin cohort than in the English cohort. This suggests that the clinical profile of the MCI group varied across the two language cohorts, which may help explain some of the differences in classification performance. For pAD, differences in clinical severity are harder to assess because the Mandarin recordings lacked MMSE scores and the pooled group combined diagnoses from different sources.}

\rev{The language-specific results reflect the cohorts, elicitation tasks, and transcription procedures represented in each language. The Greek results are descriptive given the five test recordings and the absence of an MCI group. Evaluation in an independent cohort using comparable tasks and diagnostic criteria would help determine which feature associations and performance patterns persist across settings.}

\backmatter

\section*{Declarations}

\bmhead{Acknowledgements}
This study was supported by the Department of Science and Technology of Guangdong Province (2023A0505050118) and \rev{European Research Council (ERC-2023-SyG, 101118756)}.

\bmhead{Conflict of interest}
None. 

\bmhead{Author contributions}
Yonghua Huang: Investigation, methodology, software, formal analysis,  writing – review and editing.
Ercong Nie: Investigation, software, writing – review and editing.
Hong Jiang: Conceptualization, data curation, funding acquisition. 
Wolfram Hinzen: Conceptualization, supervision, writing – review and editing.
Rui He: Conceptualization, methodology, resources, data curation, formal analysis, software, validation, visualization, supervision, writing – original draft, writing – review and editing, funding acquisition.

\bmhead{Ethical approval}
\rev{Not applicable to the present study, which involved only secondary
analysis of previously collected data. Ethical approval for the original
data collection was obtained by the respective source studies.}

\bmhead{Consent to participate}
\rev{Not applicable to the present study. Informed consent to participate
was obtained by the respective source studies during the original
data collection.}

\bmhead{Consent to publish}
\rev{Not applicable.}

\bmhead{Data availability}
This study used existing datasets from TAUKADIAL, ADReSSo, ADReSS-M, \rev{the DementiaBank Kempler, English Lu, and Mandarin Lu corpora,} and the NCMMSC 2021 Alzheimer’s Disease Recognition Competition. Access to DementiaBank data is subject to the corresponding data-use agreement, while the remaining datasets are available from their original repositories or sources as described in the cited publications. No new participant data were collected for this study.

\bmhead{Code availability}
Code used for data processing, feature extraction, model training, and evaluation will be made publicly available at https://github.com/yhhde/adp.

\bibliography{sn-bibliography}

\begin{appendices}
\renewcommand{\theHtable}{appendix.\thesection.\arabic{table}}

\section{Computational linguistic features}\label{secA1}
Definitions of all computational linguistic features are provided in Table~\ref{tab:cl_feat_def}. \rev{PoS and morphological proportions use all Stanza words in the transcript, including punctuation. Dependency proportions use all dependency labels, including root and punctuation.}

\begin{longtable}{@{}p{0.18\textwidth}p{0.23\textwidth}p{0.51\textwidth}@{}}
\caption{Definition of computational linguistic features.}
\label{tab:cl_feat_def}\\
\toprule
\textbf{Category} & \textbf{Variable} & \textbf{Description} \\
\midrule
\endfirsthead

\multicolumn{3}{c}%
{{\tablename\ \thetable{} -- continued from previous page}} \\
\toprule
\textbf{Category} & \textbf{Variable} & \textbf{Description} \\
\endhead

\midrule
\multicolumn{3}{r}{Continued on next page} \\
\endfoot

\bottomrule
\endlastfoot

Quantity & WordNum & Total number of words in the speech sample \\
 & Sent\_Num & Total number of sentences in the speech sample \\
 & WordTTR & Word type--token ratio, measuring lexical diversity \\
 & \rev{WordCount} & \rev{Mean sentence length, computed as WordNum divided by Sent\_Num} \\

\midrule
Lexical  & Freq & Mean lexical frequency of content words (derived from the \texttt{wordfreq} Python package) \\

\midrule
PoS & ADJ\_PosR & Proportion of adjectives \\
 & ADP\_PosR & Proportion of adpositions \\
 & ADV\_PosR & Proportion of adverbs \\
 & AUX\_PosR & Proportion of auxiliary verbs \\
 & CCONJ\_PosR & Proportion of coordinating conjunctions \\
 & DET\_PosR & Proportion of determiners \\
 & INTJ\_PosR & Proportion of interjections \\
 & NOUN\_PosR & Proportion of common nouns \\
 & NUM\_PosR & Proportion of numerals \\
 & PART\_PosR & Proportion of particles \\
 & PRON\_PosR & Proportion of pronouns \\
 & PROPN\_PosR & Proportion of proper nouns \\
 & PUNCT\_PosR & Proportion of punctuation tokens \\
 & SCONJ\_PosR & Proportion of subordinating conjunctions \\
 & VERB\_PosR & Proportion of verbs \\

\midrule
Dependency & Dep\_MDD & Mean dependency distance between syntactically linked words \\
 & Dep\_Omega & Dependency-distance optimality score ($\Omega$), measuring the degree of dependency length minimization \\
 & acl\_DepR & Proportion of clausal modifiers of nouns \\
 & advcl\_DepR & Proportion of adverbial clause dependencies \\
 & advmod\_DepR & Proportion of adverbial modifier dependencies \\
 & amod\_DepR & Proportion of adjectival modifier dependencies \\
 & aux\_DepR & Proportion of auxiliary dependencies \\
 & case\_DepR & Proportion of case-marking dependencies \\
 & cc\_DepR & Proportion of coordinating conjunction dependencies \\
 & ccomp\_DepR & Proportion of clausal complement dependencies \\
 & clf\_DepR & Proportion of classifier dependencies \\
 & compound\_DepR & Proportion of compound dependencies \\
 & conj\_DepR & Proportion of conjunct dependencies \\
 & cop\_DepR & Proportion of copular dependencies \\
 & det\_DepR & Proportion of determiner dependencies \\
 & discourse\_DepR & Proportion of discourse-element dependencies \\
 & mark\_DepR & Proportion of subordinating-marker dependencies \\
 & nmod\_DepR & Proportion of nominal modifier dependencies \\
 & nsubj\_DepR & Proportion of nominal subject dependencies \\
 & nummod\_DepR & Proportion of numeric modifier dependencies \\
 & obj\_DepR & Proportion of object dependencies \\
 & obl\_DepR & Proportion of oblique nominal dependencies \\
 & punct\_DepR & Proportion of punctuation dependencies \\
 & root\_DepR & Proportion of root dependencies \\
 & xcomp\_DepR & Proportion of open clausal complement dependencies \\

\midrule
Morphological markers & Past\_TenseR & Proportion of words morphologically marked for past tense \\
 & Pres\_TenseR & Proportion of words morphologically marked for present tense \\
 & Ind\_MoodR & Proportion of words morphologically marked for indicative mood \\
 & 1\_PersonR & Proportion of words morphologically marked for first person \\
 & 2\_PersonR & Proportion of words morphologically marked for second person \\
 & 3\_PersonR & Proportion of words morphologically marked for third person \\
 & Masc\_GenderR & Proportion of words morphologically marked for masculine gender \\
 & Fem\_GenderR & Proportion of words morphologically marked for feminine gender \\
 & Sing\_NumberR & Proportion of words morphologically marked for singular number \\
 & Plur\_NumberR & Proportion of words morphologically marked for plural number \\

\midrule
Predictability & PPL & Language-model perplexity of the speech sample \\

\midrule
Semantic similarity & MeanK1 & Mean cosine similarity between consecutive content-word embeddings \\
 & VarK1 & Variance of cosine similarity between consecutive content-word embeddings \\
 & MeanK2 & Mean cosine similarity between content-word embeddings separated by two positions \\
 & VarK2 & Variance of cosine similarity between content-word embeddings separated by two positions \\
 & MeanK5 & Mean cosine similarity between content-word embeddings separated by five positions \\
 & VarK5 & Variance of cosine similarity between content-word embeddings separated by five positions \\
 & MeanStat & Mean cosine similarity of content-word embeddings to the overall semantic centroid of the sample \\
 & VarStat & Variance of cosine similarity of content-word embeddings to the overall semantic centroid \\
 & MeanCuml & Mean cosine similarity between content-word embeddings and the cumulative semantic centroid \\
 & VarCuml & Variance of cosine similarity between content-word embeddings and the cumulative semantic centroid \\
 & MeanG & Mean pairwise cosine similarity among all content-word embeddings in the sample \\
 & VarG & Variance of pairwise cosine similarity among all content-word embeddings in the sample \\

\midrule
Reducibility & IDim & Intrinsic dimensionality of the content-word embedding space \\

\end{longtable}

\section{LLM as a judge for discourse ratings} \label{secA2}

To capture higher-level discourse characteristics that are difficult to operationalize using conventional computational linguistic measures, we used Qwen3-32B \cite{yang_qwen3_2025} as an LLM judge. Following previous work using LLMs to quantify clinically relevant linguistic characteristics in spontaneous speech \cite{heitz_linguistic_2025}, each transcript was evaluated on six dimensions: coherence, content, tangentiality, empty speech, compensatory strategies, and reduced speech episodicity.

Each dimension was rated on a seven-point scale, with higher values indicating greater impairment in the corresponding characteristic. The model was also required to provide a transcript-grounded justification for each rating. Only the numerical ratings were used as features in the downstream classifier. The prompt is reproduced below.

\begin{lstlisting}[caption={Rating prompt used for LLM-as-a-judge on discourse rating.},
label={lst:llm_rating_schema}]
{
  "Coherence": {
    "rating": null,
    "scale_definition": "1 = Passage is highly coherent, makes complete sense, words are well-ordered. No disorganization. 4 = Some instances of mild disorganization or minor derailments, but overall meaning is interpretable. 7 = Whole passage is incoherent, possibly 'word salad', lacking connection and logical structure.",
    "justification": "[Your justification and specific examples from the transcript for Coherence, explaining how the response fits the defined scale at the given rating.]"
  },

  "Content": {
    "rating": null,
    "scale_definition": "1 = Information provided is highly accurate, relevant, and comprehensive for the task (e.g., all key elements of the picture(s) are described well). 4 = Most key information is provided with reasonable accuracy and relevance, but some omissions or minor inaccuracies may be present; content may be somewhat impoverished. 7 = Severe poverty of content; information is largely inaccurate, irrelevant, or minimal in relation to the task.",
    "justification": "[Your justification and specific examples for Content, explaining how the response fits the defined scale at the given rating.]"
  },

  "Tangentiality": {
    "rating": null,
    "scale_definition": "1 = Speech remains entirely focused on the topic/task (describing the picture(s)); no irrelevant deviations. 4 = Occasional, brief deviations or loosely connected comments, but speaker generally returns to the topic. 7 = Frequent or extended deviations to irrelevant topics; speech largely fails to address the primary topic/task.",
    "justification": "[Your justification and specific examples for Tangentiality, explaining how the response fits the defined scale at the given rating.]"
  },

  "EmptySpeech": {
    "rating": null,
    "scale_definition": "1 = Speech is concise and conveys substantive information efficiently. No reliance on vague terms, excessive circumlocutions, or empty phrases. High idea density. 4 = Some instances of nonspecific language, circumlocutions, or reliance on fillers; idea density is somewhat reduced, but core meaning is generally conveyed. 7 = Speech is predominantly vague, relies heavily on circumlocutions, nonspecific terms, and empty phrases, conveying very little substantive information despite word count. Very low idea density.",
    "justification": "[Your justification and specific examples (e.g., of circumlocutions, vague terms, repetitions contributing to emptiness) for Empty Speech, explaining how the response fits the defined scale at the given rating.]"
  },

  "CompensatoryStrategies": {
    "rating": null,
    "scale_definition": "1 = No linguistic patterns suggestive of being used as compensatory strategies. Speech is direct and does not indicate active management of underlying difficulties. 4 = Some linguistic patterns (e.g., occasional circumlocutions, revisions, self-corrections) are present that might be inferred as attempts to compensate for minor cognitive-linguistic difficulties, but they are not pervasive. 7 = Frequent and prominent use of multiple linguistic patterns (e.g., extensive circumlocutions, excessive question-asking, many revisions/repetitions) strongly inferred to be compensatory strategies to manage significant underlying cognitive-linguistic difficulties.",
    "justification": "[Your justification and specific examples (e.g., of circumlocutions, revisions, question-asking) and your inference about their compensatory nature, explaining how the response fits the defined scale at the given rating.]"
  },

  "ReducedSpeechEpisodicity": {
    "rating": null,
    "scale_definition": "1 = Descriptions are rich in episodic utterances, vividly portraying dynamic, specific, ongoing events in the picture(s) from a current experiential perspective. 4 = Some tendency towards static or generic descriptions, but episodic utterances describing specific events are still present. 7 = Descriptions are largely devoid of episodic utterances, primarily consisting of static, generic, or indefinite statements; or, any decrease in episodic description is largely replaced by off-task/incomplete utterances rather than non-episodic scene description.",
    "justification": "[Your justification and specific examples for ReducedSpeechEpisodicity, explaining how the response fits the defined scale at the given rating.]"
  }
}
\end{lstlisting}

\section{\rev{Cohort coverage \& exploratory analyses}}\label{secA3}

\rev{The cohort inventory reports the recordings used in this study. MMSE summaries use one observation per participant within each reported group.}

\begin{table}[htbp]
\caption{\rev{Recording counts by analytical metadata stratum.}}\label{tab:revision_corpus}
\centering
\begin{tabular*}{\linewidth}{@{}llrrr@{}}
\toprule
\rev{Source label} & \rev{Language} & \rev{HC} & \rev{MCI} & \rev{pAD} \\
\midrule
\rev{ADReSS-M} & \rev{Greek} & \rev{28} & \rev{0} & \rev{26} \\
\rev{ADReSSo} & \rev{English} & \rev{115} & \rev{0} & \rev{122} \\
\rev{English Lu Corpus} & \rev{English} & \rev{27} & \rev{2} & \rev{16} \\
\rev{Kempler} & \rev{English} & \rev{0} & \rev{0} & \rev{4} \\
\rev{NCMMSC} & \rev{Mandarin Chinese} & \rev{29} & \rev{75} & \rev{17} \\
\rev{TAUKADIAL} & \rev{English} & \rev{93} & \rev{153} & \rev{0} \\
\rev{TAUKADIAL} & \rev{Mandarin Chinese} & \rev{129} & \rev{132} & \rev{0} \\
\rev{Mandarin Lu (Taiwan)} & \rev{Mandarin Chinese} & \rev{0} & \rev{0} & \rev{51} \\
\bottomrule
\end{tabular*}
\end{table}

\begin{table}[htbp]
\caption{\rev{Participant-level MMSE by language and diagnosis among available scores.}}\label{tab:revision_mmse}
\centering
\begin{tabular*}{\linewidth}{@{}llrr@{}}
\toprule
\rev{Language} & \rev{Diagnosis} & \rev{$n$} & \rev{Mean (SD)} \\
\midrule
\rev{Greek} & \rev{HC} & \rev{28} & \rev{28.82 (1.16)} \\
\rev{Greek} & \rev{pAD} & \rev{26} & \rev{20.96 (4.57)} \\
\rev{English} & \rev{HC} & \rev{145} & \rev{29.03 (1.08)} \\
\rev{English} & \rev{MCI} & \rev{51} & \rev{27.69 (1.22)} \\
\rev{English} & \rev{pAD} & \rev{125} & \rev{17.78 (5.43)} \\
\rev{Mandarin Chinese} & \rev{HC} & \rev{43} & \rev{28.93 (1.32)} \\
\rev{Mandarin Chinese} & \rev{MCI} & \rev{44} & \rev{23.70 (4.31)} \\
\bottomrule
\end{tabular*}
\end{table}

\begin{table}[htbp]
\caption{\rev{Held-out test macro-F1 for the full feature-based model.}}\label{tab:revision_transfer}
\centering
\begin{tabular*}{\linewidth}{@{}lrrrr@{}}
\toprule
\rev{Language} & \rev{Recordings} & \rev{Participants} & \rev{Pooled train} & \rev{Language held out} \\
\midrule
\rev{Greek} & \rev{5} & \rev{5} & \rev{0.762} & \rev{0.429} \\
\rev{English} & \rev{57} & \rev{37} & \rev{0.553} & \rev{0.184} \\
\rev{Mandarin Chinese} & \rev{40} & \rev{23} & \rev{0.520} & \rev{0.422} \\
\bottomrule
\end{tabular*}
\end{table}

\clearpage

\rev{The five features in Table~\ref{tab:revision_effects} were identified in the original pooled feature-importance analysis. We now summarize each feature using the median across recordings per participant and compare clinical groups with HC within language using Cliff\textquotesingle s $\delta$. One participant had recordings under two diagnoses and was excluded from these contrasts. Positive values indicate higher feature values in the clinical group. The 95\% percentile intervals use 4,000 bootstrap draws within diagnosis and are unadjusted for multiplicity. These comparisons are exploratory.}

\begingroup\small\setlength{\tabcolsep}{3pt}
\begin{longtable}{@{}llccc@{}}
\caption{\rev{Within-language feature differences relative to HC.}}\label{tab:revision_effects}\\
\toprule Language & Feature & Group & Group/HC $n$ & $\delta$ [95\% CI] \\
\midrule\endfirsthead
\toprule Language & Feature & Group & Group/HC $n$ & $\delta$ [95\% CI] \\
\midrule\endhead
\bottomrule\endlastfoot
\rev{Greek} & \rev{Perplexity} & \rev{pAD} & \rev{26/28} & \rev{-0.22 [-0.53, +0.08]} \\
\rev{Greek} & \rev{Pronoun proportion} & \rev{pAD} & \rev{26/28} & \rev{+0.22 [-0.10, +0.52]} \\
\rev{Greek} & \rev{Mean sentence length} & \rev{pAD} & \rev{26/28} & \rev{-0.22 [-0.51, +0.08]} \\
\rev{Greek} & \rev{Mean dependency distance} & \rev{pAD} & \rev{26/28} & \rev{-0.26 [-0.56, +0.04]} \\
\rev{Greek} & \rev{Intrinsic dimensionality} & \rev{pAD} & \rev{26/28} & \rev{-0.01 [-0.33, +0.29]} \\
\rev{English} & \rev{Perplexity} & \rev{MCI} & \rev{53/173} & \rev{-0.30 [-0.46, -0.13]} \\
\rev{English} & \rev{Perplexity} & \rev{pAD} & \rev{142/173} & \rev{+0.43 [+0.30, +0.53]} \\
\rev{English} & \rev{Pronoun proportion} & \rev{MCI} & \rev{53/173} & \rev{+0.29 [+0.13, +0.45]} \\
\rev{English} & \rev{Pronoun proportion} & \rev{pAD} & \rev{142/173} & \rev{+0.31 [+0.18, +0.43]} \\
\rev{English} & \rev{Mean sentence length} & \rev{MCI} & \rev{53/173} & \rev{+0.49 [+0.34, +0.62]} \\
\rev{English} & \rev{Mean sentence length} & \rev{pAD} & \rev{142/173} & \rev{-0.46 [-0.57, -0.34]} \\
\rev{English} & \rev{Mean dependency distance} & \rev{MCI} & \rev{53/173} & \rev{+0.34 [+0.18, +0.51]} \\
\rev{English} & \rev{Mean dependency distance} & \rev{pAD} & \rev{142/173} & \rev{-0.37 [-0.49, -0.25]} \\
\rev{English} & \rev{Intrinsic dimensionality} & \rev{MCI} & \rev{53/173} & \rev{-0.23 [-0.39, -0.07]} \\
\rev{English} & \rev{Intrinsic dimensionality} & \rev{pAD} & \rev{142/173} & \rev{-0.37 [-0.49, -0.25]} \\
\rev{Mandarin Chinese} & \rev{Perplexity} & \rev{MCI} & \rev{89/72} & \rev{+0.14 [-0.04, +0.32]} \\
\rev{Mandarin Chinese} & \rev{Perplexity} & \rev{pAD} & \rev{66/72} & \rev{+0.72 [+0.58, +0.84]} \\
\rev{Mandarin Chinese} & \rev{Pronoun proportion} & \rev{MCI} & \rev{89/72} & \rev{+0.13 [-0.06, +0.30]} \\
\rev{Mandarin Chinese} & \rev{Pronoun proportion} & \rev{pAD} & \rev{66/72} & \rev{+0.35 [+0.16, +0.52]} \\
\rev{Mandarin Chinese} & \rev{Mean sentence length} & \rev{MCI} & \rev{89/72} & \rev{-0.31 [-0.48, -0.13]} \\
\rev{Mandarin Chinese} & \rev{Mean sentence length} & \rev{pAD} & \rev{66/72} & \rev{-0.09 [-0.29, +0.09]} \\
\rev{Mandarin Chinese} & \rev{Mean dependency distance} & \rev{MCI} & \rev{89/72} & \rev{-0.30 [-0.47, -0.11]} \\
\rev{Mandarin Chinese} & \rev{Mean dependency distance} & \rev{pAD} & \rev{66/72} & \rev{-0.21 [-0.40, -0.01]} \\
\rev{Mandarin Chinese} & \rev{Intrinsic dimensionality} & \rev{MCI} & \rev{89/72} & \rev{-0.25 [-0.42, -0.09]} \\
\rev{Mandarin Chinese} & \rev{Intrinsic dimensionality} & \rev{pAD} & \rev{66/72} & \rev{-0.30 [-0.48, -0.11]} \\
\end{longtable}
\endgroup

\end{appendices}

\end{document}